\documentclass[submission,copyright,creativecommons]{eptcs}
\providecommand{\event}{ThEdu 2026} 
\usepackage{graphicx} 
\usepackage[svgnames]{xcolor}
\usepackage{iftex}
\usepackage{subcaption}
\usepackage{caption}
\usepackage{wrapfig}
\usepackage{hyperref}
\usepackage{enumitem}
\usepackage{listings}
\usepackage{amsmath,amssymb}

\newlength{\linenr}
\ifpdf
  \usepackage{underscore}         
  \usepackage[T1]{fontenc}        
\else
  \usepackage{breakurl}           
\fi

\title{Waterproof River: An AI Tutor for Waterproof}
\author{Dick Arends
\institute{Radboud University\\ Nijmegen, The Netherlands}
\email{dick.arends@ru.nl}
\and
Pim Otte
\institute{Utrecht University\\ Utrecht, The Netherlands}
\institute{Eindhoven University of Technology\\ Eindhoven, The Netherlands}
\email{p.j.otte@uu.nl}
\and
Miko\l{}aj Pujanek
\institute{Eindhoven University of Technology\\ Eindhoven, The Netherlands}
\email{m.p.pujanek@student.tue.nl}
\and
Jim Portegies
\institute{Eindhoven University of Technology\\ Eindhoven, The Netherlands}
\email{j.w.portegies@tue.nl}
}
\def\titlerunning{Waterproof River: An AI tutor for Waterproof}
\def\authorrunning{Arends, Otte, Pujanek, Portegies}
\begin{document}
\maketitle

\begin{abstract}
    We introduce \emph{Waterproof River}: An LLM-based tutor that augments the educational software Waterproof. In Waterproof, students can write proofs in controlled natural language.
    Waterproof River gives additional support with writing proofs in this form.
    We give an overview of its features, such as helping with syntax, asking for a hint, translating a free-form natural language proof to Waterproof syntax, and asking questions on the lecture notes.
    We present its implementation and discuss how such a tool could evolve based on in-class experience.
\end{abstract}

\section{Introduction}

Waterproof is educational software that aims to help mathematics students acquire the skill of constructing mathematical proofs \cite{wemmenhovewaterproof}.
Rather than aiming to teach students how to use a proof assistant to formalize mathematics, Waterproof leverages an underlying proof assistant to provide students with ample, immediate feedback as they write their proofs.
As with Verbose Lean \cite{massot2024teaching}, a distinguishing feature of using Waterproof over an out-of-the-box proof assistant is its layer of controlled natural language. This layer helps to flatten the learning curve when starting to work with the software, and aims to improve the transfer of skills from proving in a proof assistant to proving with pen and paper \cite{wemmenhove2026waterproof}.

Although controlled natural language can get quite far in reading like actual natural language, in comparison it is very rigid.
Only a limited number of phrasings are accepted.
A spelling mistake or a slight reformulation or reordering of a sentence can render a statement unintelligible for the parser. 

This rigidity has both positive and negative aspects.
In one of the courses in which Waterproof is used, the coupling between possible proof steps and how to achieve them with language is purposefully made quite tight, under the hypothesis that by labeling proof steps by particular language constructions, they become easier for students to recognize, remember, and apply.
The rigid language in Waterproof then reinforces this coupling.

On the other hand, the rigidity is a reason for many syntax errors. Indeed, in earlier work we have noted that students spend a lot of time fixing such errors \cite{wemmenhove2025service}.
For a first-year student just starting out with using Waterproof, a spelling mistake or a misplaced parenthesis can be very difficult to spot. Although we recently made progress by improving the error messages and by applying syntax highlighting, it remains a high priority to improve the ease of use by providing better syntax support.

Another area for improvement is the built-in hinting functionality for proofs.
A student can type \texttt{Help.}~or click a button, and Waterproof will analyze the current state of a proof and based on that guide the student on what to do next.
It can help with an immediate next step or it can indicate that a (sub)proof can be finished automatically.
A strong point is that it has access to the proof state and access to proof automation capabilities.
A downside of the current help functionality is that its feedback is quite local, and gives support on the
level of tactics rather than on the level of proof strategy.

To address these issues, we have started to explore Large Language Model (LLM) support.
At the time of writing, with some caveats, general-purpose LLMs have become quite, if not very, good at writing university-level mathematical proofs in natural language \cite{chernyshev-etal-2025-u,
collins2024evaluating,wang2026survey}, and there is some indication that they can be helpful in teaching mathematical concepts \cite{pardos2024chatgpt}.
Similarly, their ability to give feedback on regular proofs is remarkable.
Further customization can greatly improve the quality of feedback,
as for instance displayed by the tool HaLLMos\footnote{See \href{https://hallmos.com}{https://hallmos.com}.}.

There are also various tools that use LLMs to write in the language of the proof assistant, such as Lean Copilot \cite{song2025lean} and LLMStep \cite{welleck2023llmstep}.
Certainly, there are also higher-end options such as AlphaProof \cite{hubert2025olympiad} or those given by autoformalization \cite{wu2022autoformalization, weng2025autoformalization}.


In attempting to integrate LLM support into Waterproof, an initial challenge is that, out of the box, current LLMs have difficulty writing proofs in Waterproof syntax.
This is because the number of proofs available online in Waterproof syntax is extremely small, and as such, LLMs have little exposure to it during training as to readily produce high-quality proofs. However, LLMs are very efficient in-context learners \cite{cahyawijaya2024llms} and it turns out that simply providing Waterproof syntax instructions in the prompt greatly improves the Waterproof-style proof-writing performance. With this approach, the LLM still makes mistakes when writing proofs, but they are much smaller. Moreover, by feeding back the proof assistant's error message to the LLM, it can often recover from mistakes in a few iterations.

Combining these insights, we have created the AI tutor \emph{Waterproof River} (below often shortened to just ``River''), that tightly integrates with Waterproof. This integration is made possible through the LSP protocol embodied in \texttt{rocq-lsp} \cite{ejgallegofleche,ejgallegorocqlsp}, and its P\'{e}tanque plugin \cite{petanque}.
It lets River interact deeply with the Rocq proof assistant. River can retrieve information about the current proof, try its suggestions before presenting them to the student, and spot and correct its own initial mistakes.
This way, we hope that River makes the use of Waterproof easier and improves the proof writing skills of students.


AI currently has an enormous impact on mathematics, and its role in education should also be monitored critically in view of privacy, sustainability and ethical concerns. 
To alleviate some of these concerns, we have experimented with using  and fine-tuning open-weights models. As we report in Section \ref{se:local}, the performance of these models is reasonable for answering questions on theory, but not yet acceptable for hint generation. However, with further optimization and improvement of the underlying technology, hint generation with fine-tuned models may also be within reach.

\subsection{Course context and reception}
Waterproof River was introduced in the Analysis~1 course in the academic year 2025-2026 at the Eindhoven University of Technology (TU/e).
Among the learning objectives of the course is the ability of students to deliver rigorous proofs in analysis.
In this edition, there were almost 300 students enrolled in the course.
Every week there were two 2-hour blocks of lectures, and two 2-hour blocks of guided self- or group study.
Students handed in homework exercises; part of this homework was individual Waterproof homework, and part of the homework was group work that is handed in as (scans) of handwritten solutions or solutions in \LaTeX.

Whereas the use of Waterproof was compulsory, the use of Waterproof River was not.
We offered an installation session in which students could install Waterproof; River was mentioned, but students were not actively encouraged to install it.

Judging from the download count of Waterproof River, between 50 and 100 students used it in the course.
In the final evaluation of the course, students indicated that River was \emph{moderately useful}.
While we did not perform a systematic educational study of its use, primarily because the software was still under active development, informal observations during the guided study sessions provided qualitative insights.
Students were observed using River's features to request hints and ask for help with fixing syntactical mistakes in their Waterproof proof scripts.
Furthermore, the observed interaction patterns with the assistant were instrumental in aligning River further with its intended pedagogical purpose.

\section{Global description of River}

River is an LLM-based assistant that can interact closely with the Waterproof environment.
Just like Waterproof itself, Waterproof River is implemented as a Visual Studio Code (VS Code) extension, and is available for download at the Visual Studio Marketplace.

We purposefully chose to make Waterproof River a separate extension, independent from Waterproof, so students could have the choice as to whether to use it. In the course, students are required to use Waterproof, but we did not want to force students to use Waterproof River, given possible concerns about privacy and sustainability.

Students have access to GitHub Copilot, and therefore to River, as soon as they have a GitHub account. 
Without a further plan, the number of messages they can send in the chat is limited, but this limit can be increased through the GitHub Education plan that students can join for free.

\subsection{Fundamental differences between LLMs and Waterproof}

To properly understand the philosophy behind Waterproof River, we first have to discuss the fundamental differences between the two underlying mechanisms in Waterproof River: LLMs and proof assistants. While modern LLMs have shown to be capable of generating natural language proofs, the output of the LLM is just a statistical stream of tokens that might or might not resemble a valid mathematical argument.
In comparison, within the context of the proof assistant, with its mechanized feedback, a proof strictly is a chain of logically verifiable steps.

Tools based on LLMs are inherently non-deterministic and sensitive to changes in their input.
Using LLMs to write or check student proofs can provide promising looking and pedagogically useful feedback, when instructed or trained effectively, as can be witnessed when using the HaLLMos tool for example.
However, due to the nature of the LLM machinery, there is no guarantee that the LLM provides correct output.
Hallucinations cannot be ruled out; the LLM may overlook logical mistakes or provide a (confidently) incorrect explanation.

In contrast to this, Waterproof is built upon the deterministic fundamentals of the Rocq or Lean proof assistant.
The proof assistant verifies proofs in a deterministic and logically sound fashion, making sure that every step entered by the student follows from valid applications of definitions, axioms or proof rules.
Furthermore, the \texttt{Help.} mechanism built in to Waterproof to help guide the student always returns the same hint when executed in the same proof state.
Finally, when Waterproof accepts a student proof, the student can be sure that the written proof actually proves the exercise statement.

A central question regarding the design of Waterproof is whether it is necessary to use controlled natural language rather than adopting the native tactic languages of proof assistants like Rocq or Lean.
One might argue that the difficulty of mastering these languages could be mitigated by LLM assistance, as these models are increasingly proficient in writing proofs in those languages.
However, even with LLM support, the student is required to master the complex syntax inherent to the proof assistant.
\begin{wrapfigure}[35]{r}{0.5\linewidth}
    \includegraphics[width=\linewidth]{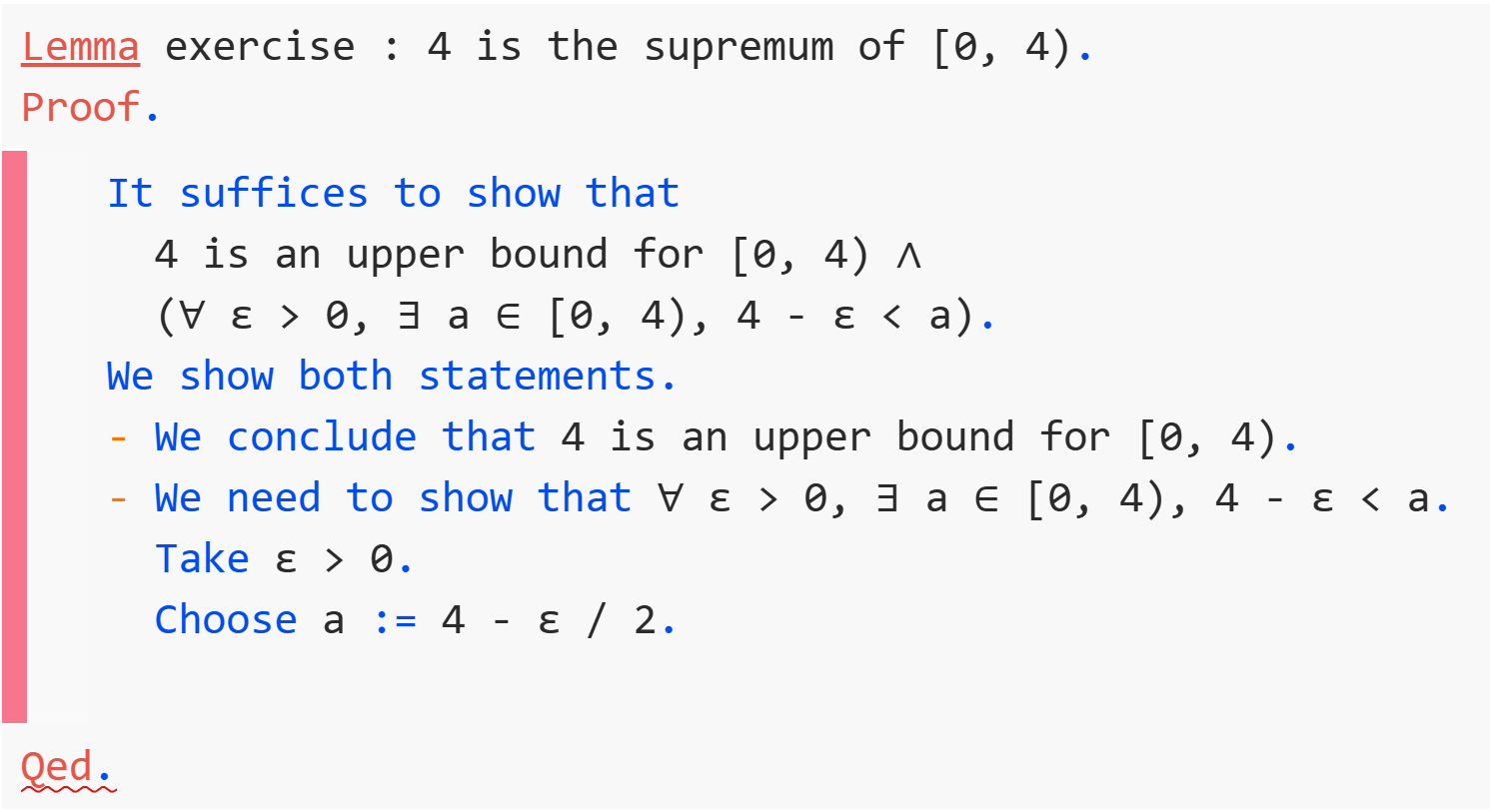}
    \includegraphics[width=\linewidth]{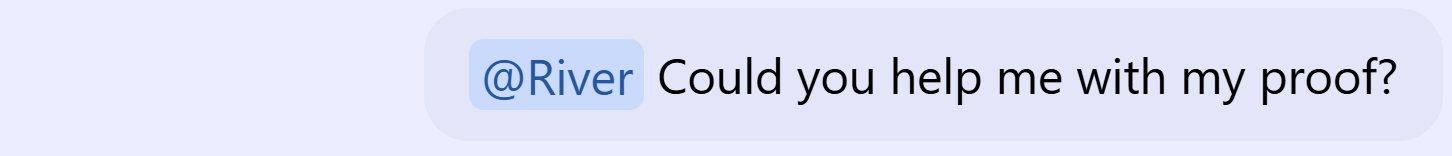}
    \includegraphics[width=\linewidth]{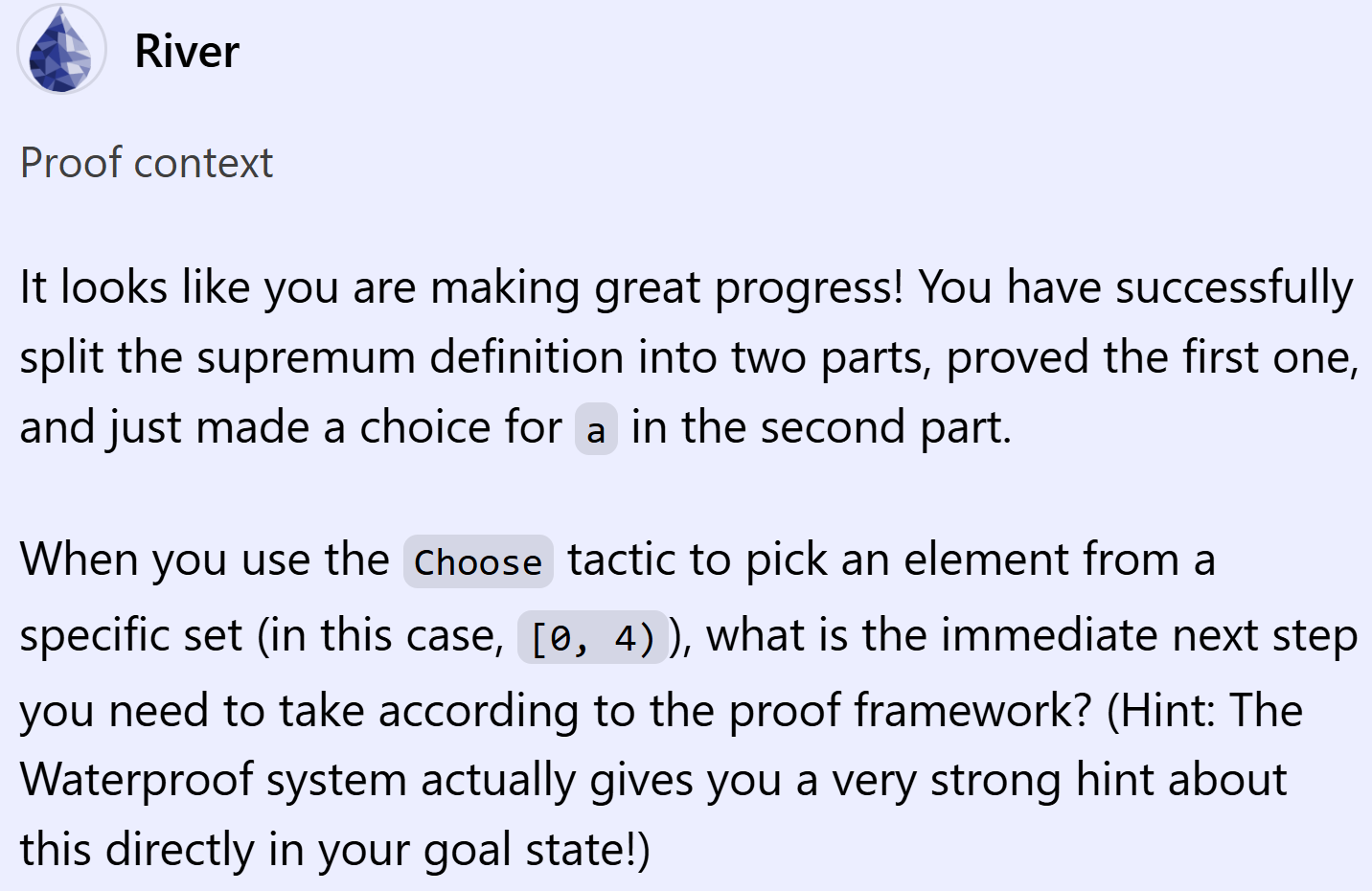}
    \includegraphics[width=\linewidth]{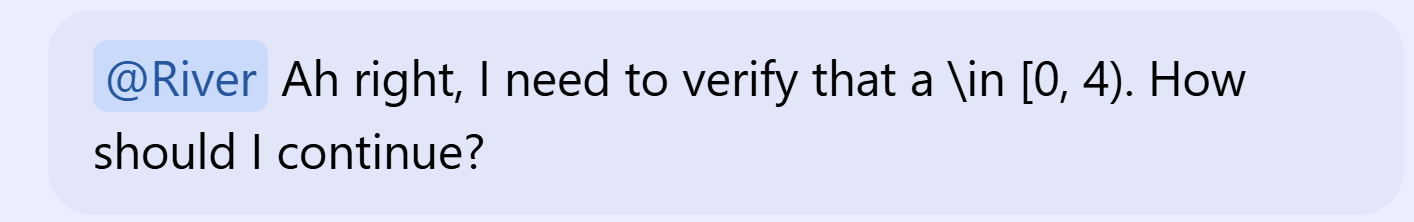}
    \includegraphics[width=\linewidth]{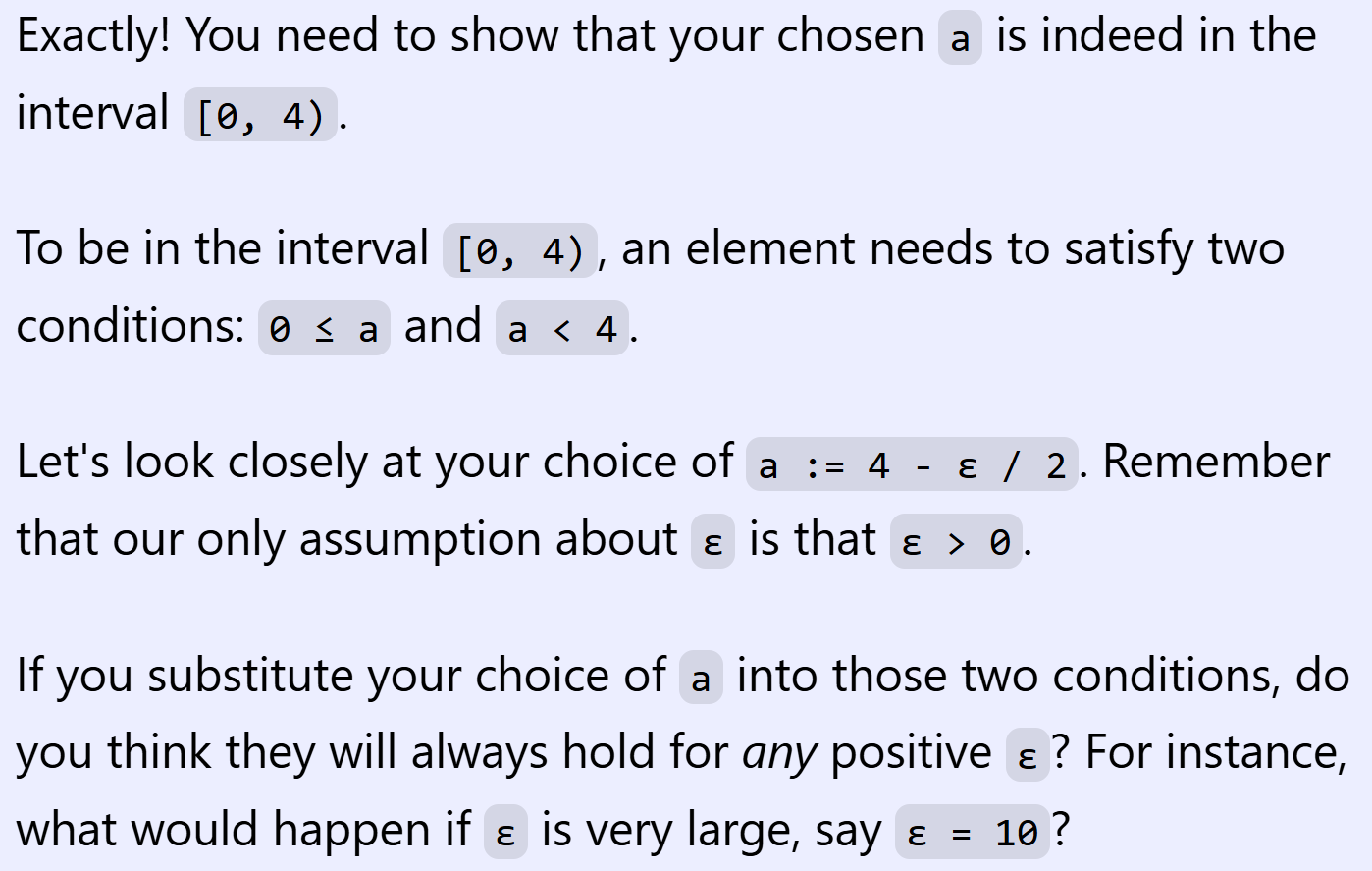}
    \caption{A free-flow conversation with River.}
    \label{fi:free-flow-conversation}
\end{wrapfigure}
This learning curve carries significant cognitive overhead, which is only justifiable when the goal is to teach students the art of formalization itself.
For a first-year mathematics course like Analysis~1, one of the learning objectives for the students is to develop the ability to construct rigorous mathematical proofs that transfer to pen-and-paper style contexts.
Since interacting with an out-of-the-box proof assistant does not inherently facilitate this transfer, Waterproof bridges this gap by employing a strict subset of natural language that preserves the readability and structure of standard mathematical arguments.
This allows student to focus on writing the mathematical arguments rather than the idiosyncrasies of the proof assistant, facilitating a better transfer of skills to writing proofs on paper \cite{wemmenhove2026waterproof}.

To conclude, the goal of Waterproof River is \emph{not} to replace the proof assistant with an LLM, \emph{nor} is it to let the LLM operate entirely independently.
Instead, the goal is to \emph{combine} the conversational and natural language capabilities of an LLM with the deterministic verification of the proof assistant, where the proof assistant acts as a source of truth for the system.
We hope to enhance Waterproof by leveraging the LLMs strong points (explaining concepts backed by literature, inferring student intent, and offering (Socratic) guidance, etc.) while minimizing the weak points (non-deterministic outputs, hallucinated or incorrect responses, etc.).

\section{Features}

We will now give a high-level overview of Waterproof River's features.
For a complementary view on River through the lens of implementation, we refer the reader to Section \ref{se:implementation}.

\subsection{Commands and conversations}

There are two main modes of interaction with Waterproof River: through commands, and in free-flow conversation.
An example of a command is \texttt{/syntaxHelp}.
By typing \texttt{@River /syntaxHelp} in the chat, a specific action of River is invoked.
Alternatively, the user could just ask \texttt{@River What is going on here?} and River will figure out by itself to look into possible syntax mistakes.
Other possible commands are \texttt{/hint} and \texttt{/translateProof}.

Although we do communicate to students the possibility to use commands, it was our expectation that students would mostly use River as a chat participant in a free-flow conversation.
The commands are good for getting more reproducible behavior and therefore also for debugging.

Figure \ref{fi:free-flow-conversation} shows a free-flow conversation with River, in which River is relying on the `Gemini Pro 3.1 preview' model. Note how River in first instance refers to the feedback that the Waterproof software itself has already given (and it has access to). Later in the conversation, River makes the student aware of a prior choice that wouldn't work. Instead of providing the answer, River asks a question to the student.
This exchange between student and assistant illustrates the ideal pedagogical behavior we aim for with River, though consistently
maintaining such a level of restraint across all interactions remains an ongoing challenge. Repeating the same experiment several months later, over the course of $15$ conversations about the same proof  as in Figure \ref{fi:free-flow-conversation} and variations on the same question asked, the `auto' model (which for every run resulted in \texttt{mai-code-2-flash}) identified the logical mistake $15$ times. However, in $7$ of these $15$ conversations the assistant also immediately gave the fix for this mistake as a Waterproof step.

\subsection{Help with syntax}

\begin{figure}
    \begin{subfigure}{0.56\linewidth}
    \includegraphics[width=\linewidth]{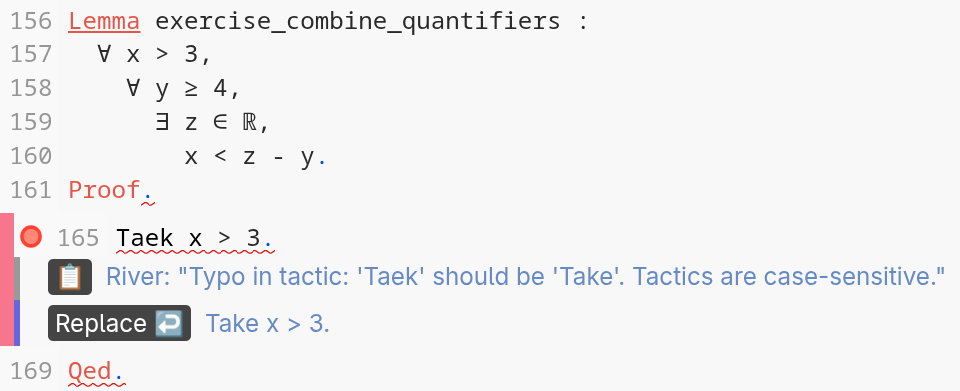}
    \caption{Editor window}
    \label{fig:syntax-error-editor}
    \end{subfigure}
    \hfill
    \begin{subfigure}{0.42\linewidth}
        \includegraphics[width=\linewidth]{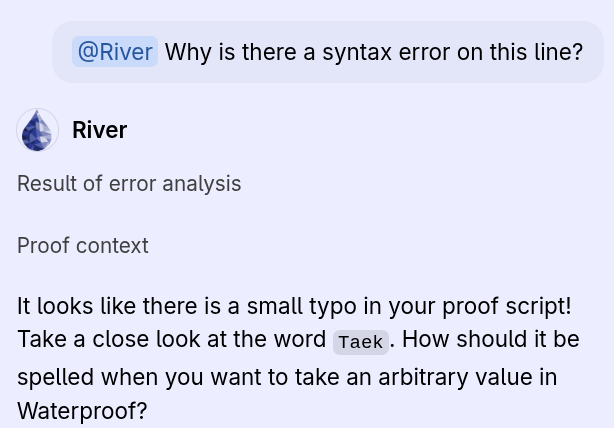} 
        \caption{Chat response}
        \label{fig:syntax-error-chat}
    \end{subfigure}
    \caption{An example of a Waterproof proof script with a syntactical mistake: \texttt{Take} is misspelled as \texttt{Taek}. River has added a diagnostic message inside the editor, including an option to automatically fix the spelling mistake.}
    \label{fig:river-syntax-error-with-suggestion}
\end{figure}

Figure \ref{fig:river-syntax-error-with-suggestion} illustrates how River helps with a syntax mistake.
In the example, the user has misspelled \texttt{Take} as \texttt{Taek}.
Next, River is asked for help by asking the question ``Why is there a syntax error on this line?'' in the chat.
River gives an answer in the chat (Figure \ref{fig:syntax-error-chat}), but note that the interaction with River is not limited to that.
It also gives an explanation of the error in the editor itself, and even provides a button to carry through the correction (Figure \ref{fig:syntax-error-editor}).


%

Originally, our implementation was based on providing the LLM with all lines containing errors.
However, this revealed an issue: if one line in a Waterproof document is incorrect, it often has implications for the following lines, which are then also likely to become incorrect according to the parser. As a result, the LLM was usually presented with many lines, which made it difficult to pinpoint the true problem area. 
Consequently, we have decided to present River only with the syntax error at the cursor position, for which it often has enough information to suggest a sensible fix.

\subsection{Asking for a hint}


A key feature of Waterproof River is the close integration with a proof assistant in the background.
The proof assistant allows us to verify whether the proof steps suggested by the LLM will actually work in Waterproof.
By leveraging this system, the students can request hints from River, which are automatically verified before being presented, ensuring accuracy and preventing the assistant from giving misleading advice. We provide the details of this system in Section \ref{subsec:hinting}.

\subsection{Translating a proof}
\label{se:translating}

\begin{figure}
    \centering
    \begin{subfigure}{0.48\linewidth}
    \includegraphics[width=\linewidth]{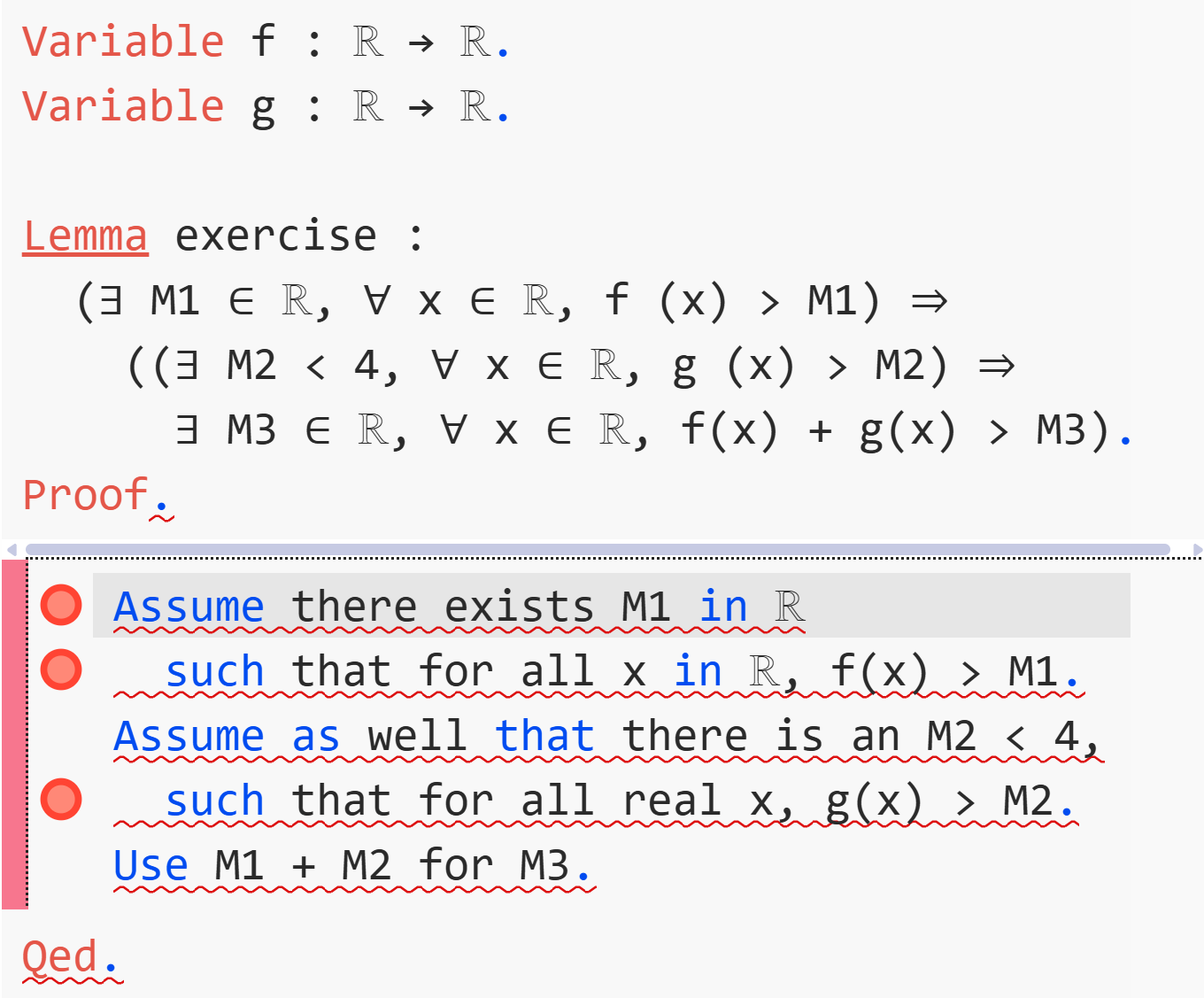}
    \caption{A proof to translate}
    \label{fi:proof-to-translate}
    \end{subfigure}
    \hfill
    \begin{subfigure}{0.5\linewidth}
        \includegraphics[width=\linewidth]{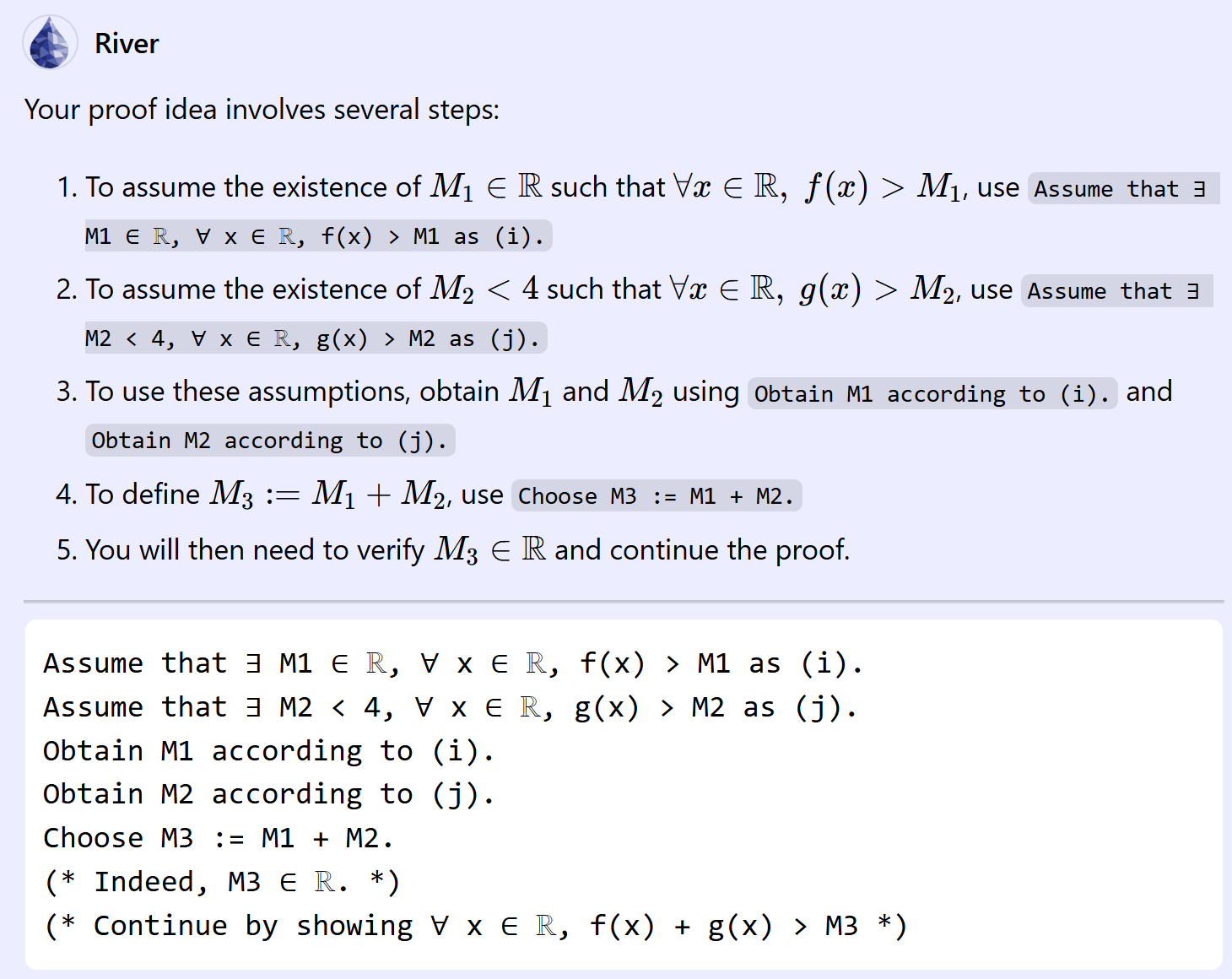} 
        \caption{Translation suggested by River}
        \label{fi:translation-suggestion}
    \end{subfigure}
    \caption{Illustration of the proof translation feature.}
\end{figure}

Taking the idea of fixing syntax errors a bit further, we implemented functionality by which River can translate (part of) a proof from natural language to Waterproof syntax.
Consider for instance the proof in Figure \ref{fi:proof-to-translate}.
The proof contains the correct idea, but is not written in the required syntax.
When asking the assistant to translate the proof, even with the free GPT-4.1 backend, it gives the suggestion as in
Figure \ref{fi:translation-suggestion}.
As part of its functionality, River would explain the fixes it made, which are hopefully helpful for students learning the more rigid syntax.

The implementation challenge here is a) not to correct existing mathematical mistakes, and b) not to complete the proof beyond what the student provided.
The answer by the assistant is not perfect in this sense, as it already suggests the extra domain check on the constant \texttt{M3}.
Tuning an assistant to adhere to pure translation without fixing mistakes turned out to be quite difficult. This lack of precise control over outputs is a drawback inherent to LLM-based applications, which is discussed further in Section~\ref{se:discussion}. 

\begin{wrapfigure}[18]{R}{0.4\linewidth}
    \includegraphics[width=\linewidth]{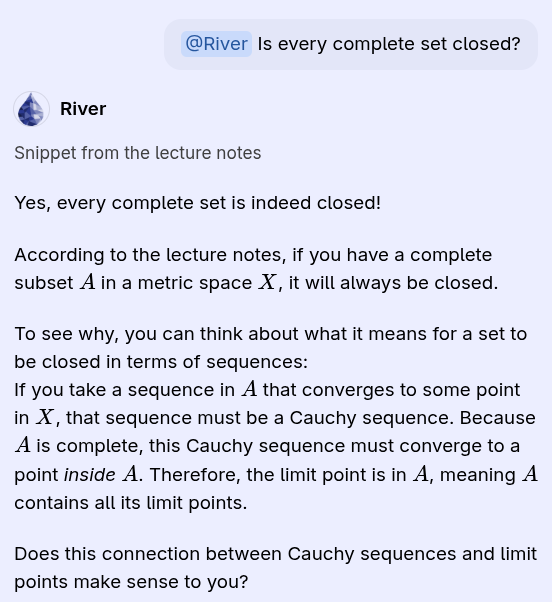}
    \caption{River responds to a question about the mathematical theory by making use of a snippet from the lecture notes.}
    \label{fig:river-theory-question}
\end{wrapfigure}

\subsection{Helping students with the mathematical theory}
\label{se:helping-with-theory}
While modern LLMs contain extensive mathematical knowledge, this knowledge may not align with conventions, notations, and definitions used in a given course or curriculum (e.g., Analysis~1).
To ensure that theoretical answers are given in the style that the student is accustomed to, we have implemented an information retrieval mechanism that gives River access to the lecture notes used during the course.

Using this mechanism, River can query the specific course material dynamically when answering questions.
Consequently, the assistant formulates responses that are more mathematically accurate and aligned with the material as presented during the lectures.
In the end this allows the conversation with the student to go into depth about the theory as can be seen in Figure \ref{fig:river-theory-question}.


\section{Implementation}
\label{se:implementation}

We will now describe Waterproof River from the perspective of its implementation\footnote{For full implementation details, such as exact prompts, please see \href{https://github.com/impermeable/waterproof-river}{https://github.com/impermeable/waterproof-river}.}.

River is implemented as a VS Code extension using the VS Code Chat Participant API. This API facilitates communication between VS Code extensions and the LLMs available as part of GitHub Copilot, thereby allowing easy integration of Waterproof with LLMs.

As part of its prompt the LLM receives: a brief description of Waterproof, the Waterproof tutorial file, a few (small) sections from the lecture notes with explanations on how to prove certain statements, and a description of the role we want the assistant to take up.
In its current version, River initially acts as a Socratic tutor, guiding the students to find the answers on their own by asking questions. However, it does try to intuit the user's frustration level, and it is allowed to become progressively more helpful if this level rises. To reinforce this behavior, we use a technique called few-shot prompting, where we give a few examples of user inputs (e.g., proof scripts) accompanied by the answers we expect the assistant to provide.

\subsection{Tool use}

Tools provide a standard way for an assistant to delegate tasks, perform computations, or retrieve information.
Among the tools available to River is a tool that retrieves the current proof context, a tool that can speculatively try a Waterproof proof step to see if it would actually be accepted by Waterproof, and a tool that can retrieve content from the lecture notes.

\paragraph{Tool calling loop}

The interaction between the LLM and its available tools is governed through a so-called \emph{tool-calling loop}.
This works roughly in the following way.
\begin{enumerate}
\item The initial prompt to the LLM includes a list of available tools, with explanations to the LLM on what tool it can or should use and in what situation.
\item Based on this prompt, the LLM will generate a response. This response can be text to the user, but it can also be a number of tool call requests.
\item In the situation the LLM requests to call certain tools, we invoke those tools and store the return values.
\item Next, we append the results of the tool call to the original model prompt in the form of \emph{tool response} and send over the prompt to the LLM.
\item The steps 2-4 above repeat until the LLM outputs a final text response that has no further tool calling requests.
\end{enumerate}

\noindent
To give a brief illustration of how this tool calling loop is leveraged in River, we present the main categories of tools in River below.

\paragraph{Inspecting the state of a proof}
In order to give proper context-aware guidance to the student, River is equipped with a set of tools that allow it to inspect the current proof state.
In a proof assistant, a proof script gradually moves the proof from one state to the next.
A given state contains information on what has been proven up to that point, and which aspects are still to be shown.
This set of tools gives River a detailed view on the current situation of the student, in a form that is complementary to just the mere proof script.
River has access to tools that operate on two different levels:
\begin{itemize}
    \item \textbf{Text document}: The text document contains the exercise statement and potentially a partial proof that has already been written by the student. River has access to a tool that queries this information on a text document level.
    The output from this tool is returned with the addition of a `cursor marker', a special string of characters that indicates to the LLM where in the proof the student's cursor was located. 
    The cursor marker is included as the current goal and hypotheses that the student sees are dependent on the cursor position.
    \item \textbf{Proof assistant}:
    The proof assistant tracks the internal proof state, including the current goal and hypotheses as shown to the student in the `Goals' panel of Waterproof.
    Using a tool River also has access to this information\footnote{Note that we opt to hide the hypotheses from students in Waterproof by default, but we expose them to the LLM to provide more context on the state of the proof.}.
    Furthermore, this tool returns all other goals that still need to be shown.
    For example, when proving a conjunction between two statements, two sub-proof goals are generated.
\end{itemize}
For now we opt to keep the above three as separate tools and assume that the LLM will make an informed decision on what information it needs to answer the student's question.
Alternatively, we can choose to aggregate the information from the three sources and create one big `proof context' tool.

\paragraph{Evaluating a step}
A separate tool allows River to test a proposed proof step in isolation, which can be useful before presenting such a step to the user.
This functionality is implemented using the P\'{e}tanque component \cite{petanque} integrated into the \texttt{rocq-lsp} language server \cite{ejgallegofleche,ejgallegorocqlsp}, which is very well suited for this task.

P\'{e}tanque enables Waterproof to create proof environments that are independent of the current document of the user. 
In these environments, one can start from the current state the user is in, with the exact proof state, including hypotheses and what is left to show, but progress proofs independently.
By trying a proof step in such an environment, we can determine whether the step succeeds or throws an error and observe the updated proof state.
If the step fails, we can revert back to the state before trying the step and allow River to try a different approach.

Crucially, this process happens entirely in isolation from the document the student is working on, leaving the student's proof state unaffected.

\paragraph{Retrieving context from the lecture notes}

A naive approach to integrating course material would be adding the entirety of the lecture notes as text to the prompt.
However, this method suffers from two significant drawbacks.
Firstly, it introduces a substantial inefficiency regarding token\footnote{Tokens roughly measure the length of messages exchanged with the LLM.} consumption.
Not every user query requires information from the lecture notes, and the ones that do probably do not require information on all topics from the lecture notes.
Secondly, the lecture notes on their own exceed the maximum token count that we are allowed to send as a model query.
Together, this means that the inclusion of the notes is redundant for most tasks and technically infeasible.

To address these limitations, we equip River with a tool to query the lecture notes on demand.
When the LLM determines that it requires information from the lecture notes to reply to the user, it invokes this tool, passing the specific question as a parameter.
To locate relevant information in the lecture notes, a secondary (smaller) LLM evaluates the question passed to the tool against a predefined index of topics in the lecture notes to determine what parts of the notes are most likely to contain information required to answer the question.
The relevant parts of the lecture notes are then returned to the primary LLM as part of the tool's output.
This provides River with the required theoretical context to answer the student's question in the style and using the notation of the lecture notes.
Within the AI landscape, this technique represents a lightweight form of Retrieval-Augmented Generation (RAG).

We purposefully choose to create our own simplified retrieval system over a standard embedding-based RAG system and an external vector database.
Our two main reasons for this are as follows.

\begin{itemize}
    \item The River extension operates in the JavaScript runtime of VS Code. If we were to rely on a traditional vector-based RAG model, we would be required to bundle extra software that the student has to install, as we simply cannot run the embedding models in JavaScript.
    Creating external dependencies would increase the architectural complexity and further increase the installation struggles for students.
    \item Currently Analysis~1 is the only course in which River is used.
    The amount of information that we want to embed into the retrieval system is rather small.
    At this scale we suspect that using a standalone, dedicated vector database is overkill. The complexity of bundling a database would likely outweigh any potential gains in performance.
\end{itemize}

\subsection{The hinting system}\label{subsec:hinting}

In essence, the process of generating a hint for the student works as follows:
The LLM is asked to progress the proof the student is working on by giving a potential next Waterproof proof step. Then, using the proof assistant, we check the validity of the generated step.
Afterwards, when we have a valid next step for the proof, we ask the LLM to turn this step into a hint for the student, guiding them towards the next step, without giving it to the student directly.

To explain the process of creating such a verified hint in detail, we will refer to Figure \ref{fig:hint-generation}.

\noindent
\begin{minipage}[]{0.45\linewidth}
    \begin{enumerate}[series=hintgen]
      \item At the start (top of the diagram) the user triggers the pipeline, starting the verified hint generation process.
      \item Before we send a prompt to the LLM, we query Waterproof for the current proof state.
      \item The information obtained from Waterproof is then used to prepare the \emph{Hint Prompt}, which prompts the LLM to generate the next step in the Waterproof proof.
      \item We expect the LLM to respond with a step that we can try out in Waterproof. However, the LLM will sometimes return the step in an unexpected form or return no step at all.
      Therefore, there are two options:
      \begin{enumerate}[label=\alph*.]
        \item We received a step from the LLM and this step was successfully verified using Waterproof. In this case we proceed directly to Step $5$.
        \item We either received malformed output from the LLM or we got well-formed output, but verification of the generated step failed.
        In total, we try generating the next step of the proof $3$ times.
        If there are still attempts left, we go back to Step $3$, adding the previous step and the errors produced to the prompt.
        If we run out of attempts, we also proceed to Step $5$.
      \end{enumerate}
    \end{enumerate}
\end{minipage}
\hfill
\begin{minipage}[]{0.52\linewidth}
    \centering
    \includegraphics[width=\linewidth]{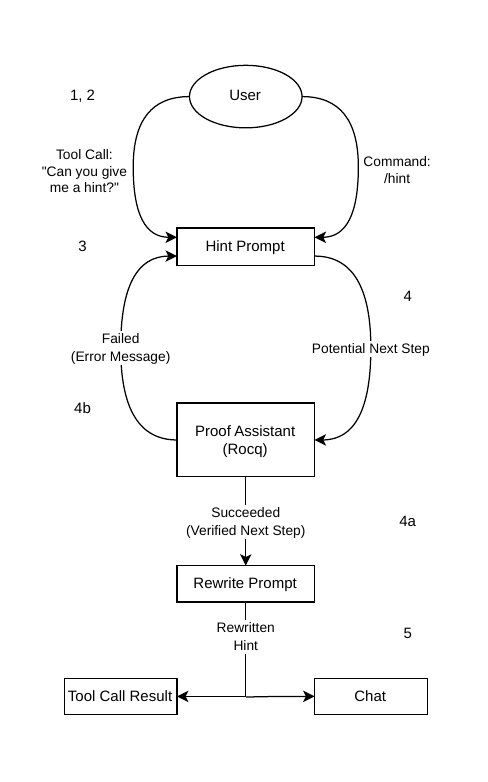}
    \captionof{figure}{Illustration of the hinting system.}
    \label{fig:hint-generation}
\end{minipage}
\begin{enumerate}[resume=hintgen]
    \item If Step $4$ resulted in the successful verification of a proof step, we prompt the LLM to generate a hint (using the knowledge of the next proof step obtained in Step $4$) suitable for giving to the student (using the \emph{Rewrite Prompt}).
    This second prompt serves a dual purpose.
      First, it enables River to generate a hint informed by the verified next step of the proof, ensuring that the LLM has an understanding of the correct logical progression of the proof.
      Crucially, the hint must not reveal the next step to the student, as doing so would hinder the student's independent construction of the solution. 
      There is no rigorous safeguard against the LLM providing the solution. Instead we rely on the model's instruction adherence to maintain a Socratic dialogue with the student.
      Second, the rewrite prompt ensures that the hint is adapted to the specific context of the current conversation with the student.
    
      If, however, River could not find a step that works, then we instead ask the LLM to write a message informing the user that no verified hint could be found. 
\end{enumerate}

\section{Experiments with local deployment, fine-tuning and information retrieval}
\label{se:local}

To increase the accessibility, privacy, and pedagogical alignment of Waterproof River, we have started to investigate the feasibility of running smaller language models locally on student laptops rather than relying exclusively on cloud-based AI providers.
As these smaller models have little to no knowledge about the Waterproof language and syntax and do not allow for adding a lot of context without becoming very slow, we have fine-tuned a model to output Waterproof proof steps. This allows the model to output valid Waterproof without the need to supply information on the Waterproof language in the prompt.
Furthermore, we integrated an information retrieval system with reranking support that gives the model access to knowledge about the course.

\subsection{Motivation}
First, let us discuss what we could gain from running a language model locally.
In comparison to integration with third-party providers we see the following advantages:
\begin{itemize}
    \item \textbf{Privacy}: Using a local model, the interactions between students and the model remain on the local machine.
    Students might consider the proof attempts and conversations with River sensitive information that they do not want to share with third parties.
    
    \item \textbf{Sustainability}: By routing every student request to a cloud-hosted frontier model, we incur a substantial computation and energy footprint.
    This is a largely unnecessary environmental cost when observing that many student questions are relatively straightforward.
    Take a student that asks for a definition used during the course (and thus part of the lecture notes), using a frontier model to summarize this knowledge is overkill.
    Instead, a smaller, locally-hosted model suffices to retrieve and summarize the required knowledge, reducing energy consumption and turning River into a more sustainable product.

    
    \item \textbf{Greater control}: When operating through the standard VS Code Chat API, the \textit{system prompt} is fixed. The system prompt is used to define the behavior of the LLM and can be thought of as its `job description'. 
    The system prompt is the key place to specify the role of River as a `Socratic tutor for the Waterproof system'. Since we are not able to change the system prompt in VS Code, we have to give the model its job description via a `user message'. Depending on the model, instructions in system messages are more likely to be followed than those supplied in user messages.
    
    \item \textbf{Independence}: Relying on the Chat API in VS Code restricts us to the usage of VS Code as a platform. Specifically, the open source version of VS Code, VSCodium, does not support the Chat API. Furthermore, using the Chat API consumes students' AI credits, which are scarce in the free plan.
    Local execution eliminates these external AI dependencies and credit costs.
\end{itemize}

\subsection{Constraints}
Local execution of language models introduces strict computational constraints.
While modern cloud datacenters host massive parameter models (on the order of trillions of parameters), student hardware varies significantly. 
To establish a baseline, we assume a minimum hardware profile of $16$~GB RAM and a dedicated GPU with at least $4$~GB of VRAM (video ram, the working memory available to the GPU).
This specification accommodates older hardware, like laptops distributed through the university wide laptop program at TU/e six years ago ($2020$--$2021$), while sitting comfortably below the current hardware standards (e.g., the $2026$--$2027$ TU/e laptop features $32$~GB of RAM and an $8$~GB GPU).

Given these technical limitations, our target parameter size for this experiment was a $4$ billion parameter model utilizing full or partial GPU offloading.
When all layers of the model fit within the proposed $4$~GB of VRAM, we can run the model on the GPU. Running the model on the GPU drastically increases the text generation speed.
In the case that the model does not fit on the GPU in its entirety, because the hardware lacks sufficient VRAM, then (parts of) the model will have to be run on the CPU, with slower text generation as a consequence.
Since the text generation speed is directly linked to the responsiveness of River, the goal is to run the whole model on the GPU.

For our tests we choose \texttt{gemma-3-4b-it}, a model with $4$ billion parameters trained by Google DeepMind\footnote{See the technical report by the Gemma Team at Google DeepMind: \url{https://goo.gle/Gemma3Report}.}.
The `\verb|it|' part of the name indicates that this model has been `instruction-tuned' specifically for use in an question/answer or instruction/response setting.
We would like to stress that this model (\texttt{gemma-3-4b-it}) has close to $3$ orders of magnitude \emph{less} parameters than current state of the art models deployed in the cloud.
As such, the performance of the local model will likely fall short of the capabilities demonstrated by the larger, frontier models when it comes to generating proof steps.
Nevertheless, it is of significant interest to explore the limits of a local deployment and determine what parts of the system can be effectively offloaded to locally-hosted models.

\subsection{Evaluation of the base model}
Before spending any engineering effort on the customized architecture for Waterproof River, we evaluated the standard, non fine-tuned, local model.
Interacting with the base model provided insight into the model's out-of-the-box capabilities and the amount of engineering required to get to our goal.

\paragraph{Domain knowledge of Waterproof}


Initial testing revealed that the base model possesses no inherent knowledge of the Waterproof software or the Waterproof language.
When prompting the model with a question like ``What can you tell me about the Waterproof software?'', the model produces (partially) hallucinated responses.
For instance, one of the responses starts with:
\begin{quote}
``Okay, let's break down Waterproof Software. It's a fascinating and somewhat unique piece of software, primarily known for its ability to completely and permanently erase data from digital storage devices. It's not your typical data wiping program; it takes a radically different approach.''    
\end{quote}
This answer is supplemented with hallucinated links to a non-existent Wikipedia article and a TechRadar review.


Similarly, when the AI is asked to give the next Waterproof step to progress a proof, it either gives a very long and faulty explanation using natural language or falls back to using Rocq when the prompt indicates that we are working with a proof assistant.
%










This failure to produce Waterproof syntax indicates that out-of-the-box this model cannot be used to produce Waterproof proofs and requires fine-tuning before being used for River.

\paragraph{Mathematical theory}
Compared to its knowledge of Waterproof, the base model performs significantly better on general mathematical domain knowledge.
It successfully answers standard questions, such as providing the definition of continuity.
However, here we face the same problem as discussed in Section \ref{se:helping-with-theory}: the model's explanations frequently diverge from the style, notation, and specifics from the Analysis lecture notes.
Furthermore, relying on model internals alone offers no safeguards against hallucinated theorems, definitions, or proofs.
This mismatch and hallucination risk justify the need for a custom information retrieval system.

\paragraph{Installation and configuration complexity}
Evaluating the model locally revealed that getting GPU offloading working is non-trivial.
The required drivers and software stacks vary depending on the GPU architecture and installed drivers.
For example, during our initial testing, standard CUDA acceleration proved incompatible (due to missing software support for older drivers), forcing us to fall back to using the Vulkan library for acceleration.
This, in turn, required manually compiling a separate version of the software used.

We conclude that expecting students to manually configure these environments is unrealistic.
This highlights the need for some form of containerized or bundled deployment that is plug-and-play for students to use, if we decide to work with local LLMs.

\paragraph{Integration}
Finally, our testing showed us two distinct ways of integrating the language model into Waterproof River:
\textit{in-process execution} (interacting with the local model directly via Python or JavaScript libraries) or \textit{local API hosting} (serving the model locally and interacting with it over HTTP requests).

Because Waterproof River is a (JavaScript based) VS Code extension, local API hosting looks advantageous here.
By serving the local model behind an HTTP endpoint, we avoid the need for complex and limited JavaScript libraries for running the model within the extension.

\vspace{2em}
Ultimately, our preliminary evaluation indicated that to successfully deploy River locally on student hardware, we must address three core challenges: embedding Waterproof (syntax) knowledge (via fine-tuning), grounding the mathematical theory in the course materials (via information retrieval), and making the installation process student friendly.




\subsection{Customization}
After running the base model, it was immediately clear that we need customization in order for the model to help with Waterproof and Analysis~1 theory. We propose two customizations here:
\begin{enumerate}
    \item Fine-tune the model with the goal of generating next proof step predictions.
    \item Implement a retrieval mechanism for the relevant Waterproof and Analysis theory.
\end{enumerate}

\subsubsection{Fine-tuning}
Fine-tuning is the process of adapting a general-purpose language model to perform specific tasks.
In our case, we want to specialize the base model with the goal of predicting the next step of a Waterproof proof.

However, standard full fine-tuning, where we update all the parameters of the model, presents a practical problem.
Fully fine-tuning the model for generating proof steps means that it becomes highly specialized and loses its ability to act as a conversational tutor.
In essence we would need to run two separate models on the student's machine: one fine-tuned for predicting the next step in a proof and one for answering more general questions.
Given the earlier constraints with respect to VRAM, this is not an option.

In order to resolve this, we employ Low-Rank Adaptation (LoRA) \cite{lora}.
Instead of modifying all the model parameters, using the LoRA technique we train a small, and importantly separate, \emph{adapter}.
In particular, to make the training process feasible on constrained hardware we use QLoRA \cite{qlora}, which shrinks the memory requirement during the fine-tuning process even further by using quantization.

The adapter, next to being more efficient to train, provides us with the advantage that we only have to keep one model in memory and optionally attach the lightweight adapter.
When the student asks a question, the base model will handle this.
If the student however, activates the hint generation pipeline, the extension can activate the adapter on demand to generate the next Waterproof proof step.

\subsubsection{Data collection}
\label{se:local:datacollection}
In order for the fine tuning to work we have to create a dataset of input, output pairs.
We created a dataset of Waterproof proof step prediction by `replaying' all the proofs used for Analysis~1 homework exercises.

As an example, consider the following proof snippet in Waterproof.
\begin{lstlisting}[mathescape=true]
Lemma example_assumptions :
  $\forall$ a $\in$ $\mathbb{R}$,
    a < 0 $\Rightarrow$ -a > 0.
Proof.
  Take a $\in$ $\mathbb{R}$.
  Assume that a < 0.
  We conclude that -a > 0.
Qed.
\end{lstlisting}
Data collection for this proof captures the P\'etanque state immediately before the step on line $5$.
The input of the training pair consists of the current goal ($\forall a \in \mathbb{R}, a < 0 \Rightarrow -a > 0$), active hypotheses, the partial textual proof (empty at this point) and the lemma statement.
The corresponding target output of the pair is the next single step in the proof: `\lstinline[mathescape=true]|Take a $\in$ $\mathbb{R}$.|'.
For the remaining lines of the proof the process repeats iteratively.

Note that all the input data in the training dataset can also be obtained through Waterproof when we need the model to predict the next step in order to generate a hint for the student.

\subsubsection{Fine-tuning setup}
Due to the limited amount of VRAM available on our local development machines, the adapter training could not be executed locally.
Instead, we relied on a hosted Google Colab\footnote{\url{https://colab.research.google.com}} notebook created by Unsloth\footnote{\url{https://unsloth.ai}}.
The notebook contains a hosted version of the Unsloth Desktop app, which makes training and evaluating the trained model really easy.

The free tier of Google Colab provides access to an NVIDIA Tesla T4 GPU (with $16$~GB of VRAM).
This and the ease-of-use of the Unsloth app meant that it was straightforward to bypass the local hardware limitations.

\subsubsection{Results}
After the training process has been completed, we obtain a modular adapter that can be loaded alongside the base model.
With the adapter loaded and activated, we perform some initial tests on proof-completion prompts formatted identically to our training data (see Section~\ref{se:local:datacollection}).
Since our experiments with using a local language model serve as an exploratory feasibility study, we focus our evaluation on some qualitative benchmarks.

First, it can be immediately observed that the fine-tuned model successfully learned to adopt the controlled natural language of Waterproof.
Prompting the model to complete a Waterproof proof after training results in the following output\footnote{Extra line-breaks have been added and the output has been truncated after $6$ steps for readability.}:
\begin{lstlisting}[mathescape=true]
Choose k := n.
We need to show that k is an index sequence and c $\circ$ k converges to p.
Clearly, k is an index sequence.
We need to show that c $\circ$ k converges to p.
We need to show that $\forall$ $\varepsilon$ > 0, $\exists$ N > 0, $\forall$ n $\geq$ N, dist(c(k(n)), p) < $\varepsilon$.
\end{lstlisting}
Apart from line $3$, this entire proof script uses valid Waterproof tactics.

In comparison, when supplying the base model with the same information, we get natural language output discussing the input, how the input should be understood, and how we should arrive at the next step\footnote{The output has been truncated and the markup changed for readability, the actual output is around twice as long.}:
\begin{quote}
``Okay, let's break down the situation and determine the next logical step in the proof.

\paragraph{Understanding the Current State}

\begin{itemize}
    \item \textbf{Goal}: The goal is to find an index sequence `$k$' such that `$c \circ k$' (where `$c \circ k$' means applying `$c$' repeatedly to the elements of `$k$') converges to `$p$'.
    \item \textbf{Lemma}: We know that `$p$' is an accumulation point of `$c$'. This means that for every $\varepsilon > 0$, there exists an `$n$' such that $\left\vert c(n) - p \right\vert < \varepsilon$.
    \item \textbf{Proof-So-Far}: The proof has identified the need to find an index sequence `$k$', but hasn't yet specified \emph{how} to construct it.
\end{itemize}

\paragraph{Next Logical Step - Leveraging the Accumulation Point Lemma}

The key here is to use the fact that `$p$' is an accumulation point of `$c$'.  This provides a way to define our index sequence `$k$'.''
\end{quote}
However, while the output of the fine-tuned model appears to be syntactically correct and consists of valid Waterproof code most of the time, the logical correctness on proofs that are not in the training dataset remains poor.

Consequently, the model yields valid steps only after it is allowed to be overfitted on the training data.
Since our dataset consists of the exact proofs used for the Analysis~1 homework exercises, this overfitting effectively acts as a form of data compression: instead of learning generalized tactics to solve common goals, the adapter `memorizes' and stores the specific solutions into its weights.

While such a lack of generalization is typically seen as a flaw, in our constrained context, this compression might not necessarily be a negative outcome.
If the sole objective is to help students that do not know how to progress a homework exercise, a `memorized' or `compressed' solution can still reliably predict the next step in the proof and generate a hint based on this step. However, such a system could also be obtained by other technological means, and is ultimately still problematic in a pedagogical setting.

There are often multiple (valid) ways of proving the same exercises: from simple reorderings of sentences, to entirely different proving techniques.
When a student attempts a different approach to a proof, an overfitted model will become ineffective.
Since our model is not trained on any alternative strategies and did not generalize well enough, it cannot adapt to the new proof states.
In the worst case, the model might actively try to force the student back onto the memorized approach, thereby hindering the problem-solving process.
Therefore, while the overfitting of the model yields more correct step predictions than the base model, achieving a higher level of generalization remains critical for developing a robust and helpful tutor.

In addition to the limitations on generalization mentioned above, the local model exhibits poor adherence to supplied instructions.
Although the model is explicitly instructed to generate only a single next step, and despite being trained exclusively on single-step prediction pairs, it frequently ignores this constraint when prompted to predict a next step.
Instead of stopping after generating the next step, the model will often continue to output multiple subsequent steps (which are increasingly logically incorrect) or attempt to finish the proof at once.
At this point it is not yet clear whether the lack of instruction adherence is a consequence of the fine-tuning setup, inherent to the small model size, or something else entirely.

In conclusion, these results highlight the expansive gap in capabilities between our local prototype and cloud-hosted frontier models (such as the GPT and Gemini models).
Where frontier models reliably generate working proof steps, especially in an iterative setting as discussed in Section~\ref{subsec:hinting}, the much smaller local model fails to produce logically sound steps unless heavily overfitted.
While alternative fine-tuning strategies or a larger training dataset might mitigate some of the observed limitations, achieving high generalization on generating proof steps with a model of this scale remains a challenge. Our current experiments show that the model can learn the Waterproof language, however it still falls far behind the frontier models.
Nevertheless, the rapid evolution of LLM technology, more efficient quantization techniques, and the possibility of `weight-space programming'\footnote{\url{https://rikiyat.github.io/blog/weight-space-programming/}} suggest a promising future.
With more (and more specialized) mathematical reasoning datasets and more efficient local inference hardware, it is likely that the gap in performance between local and hosted models for next step generation will narrow, eventually making a fully locally deployed solution a viable option for educational tools like Waterproof River.
Thus, while the fine-tuning experiment shows that the model adopts the Waterproof language, further research is needed before local models to achieve performance comparable with larger models.

\subsection{Course specifics through automatic information retrieval}
As discussed above, the base language model lacks exact, course-specific mathematical definitions, language, and conventions. To directly ground the model in the theory being taught, and to simultaneously generalize Waterproof River beyond its initial domain (Analysis~1 at TU/e), we implemented a local Retrieval-Augmented Generation (RAG) pipeline operating on course lecture notes written in \LaTeX.
Our goal is that teachers can supply their raw \LaTeX\ source files, which are automatically processed and afterwards searchable by River.
This customization allows River to dynamically adapt to the language, proof style, and knowledge on the specific material of the course.

\subsubsection{Naive \LaTeX\ chunking}
To construct a searchable knowledge base, the source documents must first be divided into discrete, retrievable text segments (called `chunks').
Currently, we use a rather naive \LaTeX\ chunking strategy that splits the input documents based on the structure.
Specifically, the processor splits the documents on standard section dividers (e.g. chapters, sections, subsections, etc.) and explicitly isolates some mathematical environments (\texttt{definition}, \texttt{theorem}, \texttt{lemma}, and \texttt{proof}).

While this structural approach naturally groups related mathematical concepts together, the naive parsing logic remains a work in progress and requires some further refinement and testing. For example, it might be more informative for the model to keep a lemma statement and its proof together instead of creating two separate chunks.
Furthermore, in its current state, the chunker frequently produces low-information chunks. As an example, standalone section titles (a section title immediately followed by a subsection) are considered one chunk, but do not contain any useful information.

\subsubsection{Reranking}
The standard lookup is unable to differentiate between a relevant theorem and a textually similar but uninformative structural fragment.
To address this, we incorporate a secondary \emph{reranking model}.
The job of this second model is to score the initially retrieved chunks against the original query.

This reranking step acts as a `quality filter'. It is able to successfully identify and discard uninformative fragments, ensuring that only relevant context is added to the prompt.

Furthermore, the reranking step enables us to threshold the inclusion of information.
If all retrieved pieces of information receive a low score from the reranking model (below a set threshold), the RAG pipeline omits them all, adding no extra context to the prompt.
This behavior is especially useful for multi-turn interactions.
For instance, in a conversational follow-up message (e.g., ``Explain the last step in more detail.''), the system does not need any further information from the lecture notes and the chat history suffices.

\subsection{Applicability to larger models}
Our experiments clearly show that the lightweight local model struggles with reliably generating next Waterproof proof steps and is not yet robust enough for standalone use in Waterproof River.
However, the techniques used in the development (\LaTeX\ chunking, retrieval and reranking) can already be integrated into the existing River architecture while still using larger, cloud-based models.

We foresee two benefits of integrating the information retrieval pipeline.
First, it may directly improve the output quality of the model further.
By grounding state-of-the-art models in the exact definitions and conventions of the course, we can hopefully reduce the mismatch between language styles or notations.
Second, the model is currently supplied a lot of information on Waterproof in every prompt.
For example, the model always receives information on \textit{all} available Waterproof proof steps, even though just a single proof step may be relevant to answer the student's question.
Using proper retrieval techniques we might be able to shrink the prompt size significantly without reducing output quality (and hence improve token efficiency), by only injecting relevant information on Waterproof.

\section{Discussion}
\label{se:discussion}

The random behavior and input sensitivity of LLMs introduce numerous challenges for our application.  LLM output is never exactly reproducible without exact control over the model calls, which makes debugging very difficult, and obtaining guarantees on correct behavior impossible. An example of this was already seen in Section~\ref{se:translating}, where control over the assistant's outputs could not be achieved even in a qualitative sense: when instructed to translate a given proof without making any alterations, the LLM output still contained corrections of student mistakes, which was not desired. This lack of fine control is a limitation inherent to LLMs, and represents an open challenge in the broader field of LLM applications.
As observed in our local fine-tuning experiment (Section~\ref{se:local}), even when the small model is trained on data containing strictly one output step, it will frequently ignore this constraint and generate extra output text.

Furthermore, the difference in performance between various models is, perhaps unsurprisingly, quite large.
Whereas Gemini Pro 3.1 would consistently point out mistakes that a student would make in an earlier state of the proof, the default, and free, GPT-4.1 model often ignored the earlier mistakes.
At the same time, the number of available requests that a student could make using the stronger models is limited.
Since, in principle, one could buy extra premium requests, this is a place where inequality between students could arise.

Even though the assistant can check the veracity of the actual code suggestion it has in mind, hallucinations are not completely ruled out.
When the assistant explains a corrected mistake, it sometimes uses a wrong explanation for a proper correction.
As a simple example, it often reminds the user that Waterproof tactics always need to start with a capital letter, even if this is what the user did and the mistake is somewhere else.

Given the remarkable performance of LLMs on natural language proof writing, one could wonder whether there is any advantage to using a proof assistant for educational purposes.
Yet, advantages of rigid syntax have already been mentioned in the introduction: by using consistent language, it could be easier for students to remember the relevant patterns.
Moreover, the rigid environment of Waterproof does communicate a clear message on the rigor of mathematical rules, and therefore can help with the concept of what a formal proof is.
Finally and perhaps most importantly, also to this date, LLMs make mistakes, nevertheless students can trust that whatever Waterproof proof script counts as correct, is indeed a valid mathematical argument. 

Waterproof is available both as a VS Code extension and as an extension for VSCodium.
The latter editor does not gather telemetry information, and may therefore be preferred by some people on the basis of privacy considerations.
Unfortunately, the GitHub Copilot Chat API relies on the use of VS Code, so if students want to use River, they are currently bound to the use of VS Code.
Transitioning to a hosted architecture as described in Section~\ref{se:local} bypasses this restriction entirely, giving students free choice of platform they use and developers full control over the LLM's system prompt.

\subsection{Outlook}

Although it was a conscious decision to keep Waterproof and Waterproof River separate and modular, in the future we will need to consider integrating the two more closely.
We currently need to balance the ease-of-use of Waterproof with achieving the learning objectives, and a tighter integration might help to facilitate a better learning process.
As a concrete example, in working with Waterproof, students often need to unfold a definition.
For their learning, it would probably be better if they were probed for the definition,
but that is barely possible when students need to put this definition in the exact syntax
that Waterproof expects: Waterproof might expect $\forall x \in A, 4 \leq x$, whereas a student might type $\forall x \in A, x \geq 4$. We would not want to count the second solution as wrong.
Tighter integration with Waterproof River, and the functionality to translate proofs or at least some terms, could be a solution here; then, a student could be prompted for the definition, and River could help put it in a form that Waterproof expects.

More generally, one could wonder what would be the best mode of interaction with the LLM in an educational context.
The chat format has proven to be convenient in many programming contexts, but it does shift some of the work of the students from directly writing the proof to interacting with the chat participant.
One alternative would be for feedback to show up directly in the editor.
Another issue to consider is whether feedback and feedforward should be given independently of whether the student asks for it. This could be pedagogically useful but would rely on an automated mechanism to exercise judgment on when to provide feedback and what kind.

Although our experiments with local AI, fine-tuning and information retrieval demonstrate a promising path towards a more private, accessible, and course-specific virtual tutor, significant hurdles remain before this solution can be deployed to students.
The installation complexity to get GPU offloading working must be abstracted away.
A bundled package including all relevant software is a candidate solution here.
Additionally, future engineering efforts with regards to the \LaTeX\ chunking will probably produce higher-quality searchable chunks.
While the local model may not yet be good enough to produce proof steps, some of the techniques developed can hopefully be used in combination with larger models to improve their output quality.

While we explored fully local deployment in this research, a third alternative exists: hosting specialized, high-performance LLMs on university or national infrastructure (e.g., through SURF in the Netherlands).
This would present different opportunities and challenges.

On the one hand, moving to centralized hosting would remove the stringent computational constraints limiting the local model in our experiment.
Instead of being restricted to a 4 billion parameter model, the institution could host a significantly larger model, together with specialized fine-tuned models for next step prediction and course material, bringing performance closer to using frontier models.

On the other hand, moving to a centralized model introduces operational and administrative constraints.
The infrastructure must remain responsive when hundreds of Analysis students simultaneously use River during the guided study sessions.
Finally, a form of access control is required to ensure that the LLMs are used only by the Analysis students.

\section{Conclusion}

By augmenting Waterproof with support from an AI tutor, we combine the benefits of a rigorous proof assistant and the more free-flow communication of natural language in a way that enables the two to complement each other.
The resulting tutor, Waterproof River, is already useful in the classroom, but we foresee that further optimization and experimentation will improve its ability to help students attain the learning objectives of the course.

\paragraph{Generative AI statement}

The authors used AI in the following capacities:

\begin{itemize}
    \item \textbf{Development of River}: The software described in this paper depends on the use of an LLM. Results presented in this paper are all obtained by using different models through the VS Code Copilot interface.
    
    During development of River the authors made use of diverse Gemini models to optimize prompts and to answer general queries.
    All suggested changes to prompts were reviewed and tested by the authors before being integrated.
    GitHub Copilot models were used as a coding assistant to implement small, clearly described features during development.
    Furthermore, a local model (\texttt{gemma-3-4b-it}) was used as part of the experimental setup for the local deployment study as discussed in Section \ref{se:local}.
    \item \textbf{Writing}: Generative AI (specifically locally hosted \texttt{gemma4-12b} and \texttt{gemma4-26b-a4b} instances) was used to assist in polishing the final version of the paper by checking grammar, spelling, and sentence structure. All AI-generated suggestions were carefully reviewed and implemented by the authors themselves. The authors take full responsibility for the final text and the results presented.
\end{itemize}

\paragraph{Acknowledgments}

We would like to thank Jannick Koppe, Vivan van de Laar, Luis Rodriguez Pacheco, Janis Stepanovs, Dani Stoyanova, Milan Zweers, Tygo Danen, Damyan Dimov, Micha\l{} Greszta, Esm\'ee Habraken, Ignas \v{S}ablinskas and Sophie de Swart for making two prototypes that formed the basis for River as a part of the Multidisciplinary CBL course. We thank 4TU+.AMI and the Drive program at Eindhoven University of Technology for financial support.
Furthermore, we thank Emilio Jes\'{u}s Gallego Arias for his assistance with Waterproof and Waterproof River, and for his valuable tools and expertise.

\bibliographystyle{eptcs}
\bibliography{references}

\end{document}